\documentclass[letterpaper, 10 pt, conference]{ieeeconf}  

\IEEEoverridecommandlockouts                              

\usepackage[dvipsnames,table,xcdraw]{xcolor}
\usepackage{amsmath} 
\usepackage{dsfont}
\usepackage{xargs}  

\usepackage[utf8]{inputenc}
\usepackage[T1]{fontenc}
\usepackage[english]{babel}
\usepackage{fontawesome5}
\usepackage{tabularx}
\usepackage{lipsum}
\usepackage{hhline}
\usepackage{bm}
\usepackage{pdfpages}
\usepackage{acro}
\usepackage{bookmark}
\usepackage{subcaption}
\usepackage{etoolbox}
\usepackage{wrapfig}
\usepackage{stmaryrd}
\usepackage{rotating}
\usepackage{mwe}
\usepackage{multicol}
\usepackage{multirow}
\usepackage{lettrine}
\usepackage{tikz}
\usetikzlibrary{calc}
\usepackage{environ}
\usepackage{adjustbox}
\usepackage{siunitx}
\usepackage{pifont}
\usepackage{mathtools}
\usepackage{amsmath,amssymb}
\usepackage{mdframed}
\usepackage{pgfplots}
\pgfplotsset{compat = newest}
\usepackage{booktabs}
\usepackage{tcolorbox}

\definecolor{Siena}{RGB}{150,72,25}

\newcommand{\sectionref}[1]{Section~\ref{sec:#1}}
\newcommand{\tableref}[1]{Table~\ref{tab:#1}}
\newcommand{\figureref}[1]{Fig.~\ref{fig:#1}}

\newcommand{\eg}[0]{\textit{e.g.},\ }
\newcommand{\etal}[0]{\textit{et al.}\ }
\newcommand{\ie}[0]{\textit{i.e.}\ }
\newcommand{\userquote}[1]{\textit{``#1''}}
\newcommand{\qq}[1]{``#1''}
\newcommand{\study}[1]{\textbf{Study #1}}
\newcommandx{\pvalue}[2][1=.05,2=*]{$p<$#1$^{#2}$}

\newcommand{\mibi}[0]{\textsc{Base}}
\newcommand{\humannav}[0]{\textsc{WnG}}

\newcommand{\robotincrowd}[0]{Robot in Crowd}
\newcommand{\ghostincrowd}[0]{Ghost in Crowd}
\newcommand{\spb}[0]{SPB}
\newcommand{\rw}[0]{RW}

\newcommand{\hc}[0]{HC \textbf{↓}}
\newcommand{\tc}[0]{EC \textbf{↓}}
\newcommand{\dhmin}[0]{$DH_{\text{min}}$ (m) \textbf{↑}}
\newcommand{\psc}[0]{PSC (\%) \textbf{↑}}

\newcommand{\hlreal}[1]{%
  \tcbox[on line, colframe=white, boxsep=0pt,
         left=1pt, right=1pt, top=1pt, bottom=1pt,
         colback=blue!20]{#1}%
}

\newcommand{\hlsim}[1]{%
  \tcbox[on line, colframe=white, boxsep=0pt,
         left=1pt, right=1pt, top=1pt, bottom=1pt,
         colback=orange!15]{#1}%
}

\definecolor{lightgray}{HTML}{EFEFEF}
\definecolor{midgray}{HTML}{C0C0C0}
\definecolor{darkgray}{HTML}{9B9B9B}
\definecolor{coolred}{HTML}{E77475}
\definecolor{coolblue}{HTML}{277C9D}
\definecolor{coolgreen}{HTML}{598938}
\definecolor{coolyellow}{HTML}{FACB77}
\definecolor{coolorange}{HTML}{FF8C00}
\definecolor{coolcyan}{HTML}{3EC3B2}
\definecolor{coollightblue}{HTML}{62BCDD}
\definecolor{coolpurple}{HTML}{976AA3}
\definecolor{ColComments}{HTML}{F7C5A6}

\definecolor{softpurple}{HTML}{EDE7F6}
\definecolor{softblue}{HTML}{E6F0FA}
\definecolor{softgreen}{HTML}{E8F5E9}
\definecolor{softgrayblue}{HTML}{EEF2F7}
\definecolor{softyellow}{HTML}{FFF6E9}

\newcolumntype{M}[1]{>{\centering\arraybackslash}m{#1}}
\newcolumntype{Y}{>{\centering\arraybackslash}p}
\newcolumntype{Z}{>{\centering\arraybackslash}X}

\title{\LARGE \bf
Wait and Go: Emergent Social Navigation \\Learned from Unrendered Crowds}

\author{Mattia Racca$^{1}$, Guillaume Bono$^{1}$, Yeonsoo Park$^{2}$, Steeven Janny$^{1}$, Tomi Silander$^{1}$ \\Tommaso Colombino$^{1}$, Gianluca Monaci$^{1}$, Christian Wolf$^{1}$%
\thanks{$^{1}$Authors are with \href{http://www.europe.naverlabs.com/}{NAVER LABS Europe}, France ({\tt\small \{firstname.lastname\}@naverlabs.com}).},\thanks{$^{2}$Yeonsoo Park is with the Seoul National University, Korea; the work was done while at NAVER LABS Europe ({\tt\small ys\_park@snu.ac.kr}).}%
}

\begin{document}

\maketitle
\thispagestyle{empty}
\pagestyle{empty}

\begin{abstract}
Safe navigation among people is a long-standing challenge for mobile robots, but training reinforcement-learning policies in human-populated environments requires crowd simulation that is either costly to render or too simplistic to transfer.
We show that it is possible to achieve strong human-aware navigation behaviour by finetuning a pretrained, map-less point-goal agent inside a fast 2D crowd simulator synchronized with a 3D scene, such that pedestrians are perceived only through the agent's range sensor and a dedicated crowd encoder trained from scratch.
The human-aware behaviour of our agent is fully emergent from RL training in simulation alone, carried out in a crowd simulation populated with pedestrian behaviours such as waypoint chaining, idling, and group formation, which we generate procedurally from the navigation mesh of each scene rather than handcraft per environment.
Expanding the social capabilities of the base agent was also enabled by extending the agent's input modalities and its action space with an explicit wait action, without degrading the base 
navigation skills.
Results in simulation show strong navigation and human compliant behaviour.
We deploy the policy on a differential-drive service robot and evaluate it in three in-situ studies, including a user study with 24 participants.
The policy matches its baseline's navigation performance while key social navigation behaviours emerge like yielding instead of rerouting at blocked doorways, or slowing down at blind intersections.
\end{abstract}

\section{Introduction}\label{sec:intro}

Safe and efficient navigation in highly interactive, human-populated environments remains a fundamental challenge in robotics.
While traditional methods used explicit modelling and considered humans as any other obstacle \cite{fox1997dynamic,macenski2020marathon}, more recent deep Reinforcement Learning (RL) navigation approaches trained in simulation \cite{alyassi25} exhibit promising performance and increased robustness. 
However, such navigation agents are typically trained in static environments as it is complex and computationally expensive to simulate realistic humans in 3D simulators.
Moreover, common crowd models, while built for fidelity at trajectory level, lack the simulation of social behaviours (such as group formation), significantly limiting the richness and real-world transfer of the capabilities learned in these environments~\cite{mavrogiannis23,francis25}.

\begin{figure}
    \centering
    \includegraphics[width=0.95\linewidth]{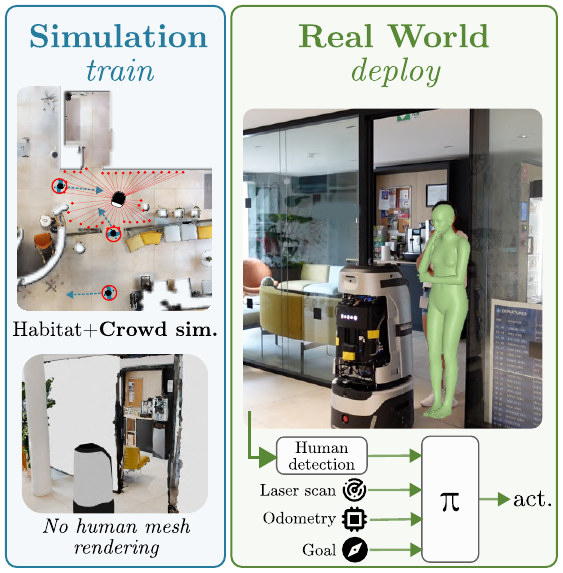}
    \caption{We end-to-end train an agent for social navigation by combining photo-realistic simulation of scenes with crowd simulation without visual rendering of people and by 
    expanding a pretrained agent's input and action modalities. We evaluate it through extensive sim-to-real experiments.
    }
    \label{fig:teaser}
    \vspace{-6mm}
\end{figure}

In this paper, we propose an alternative approach by extending an existing map-less navigation agent \cite{janny2025} trained in a static crowd-less simulator, and finetuning it in an environment where crowd members exhibit procedurally generated behaviours that combine the goal-directed behaviour of traditional crowd models with social behaviours.
Crucially, the crowd is simulated \emph{only in 2D} over the scene's navigable area, and its state (\ie the location of the crowd members) is synchronized with the 3D simulation by appropriately modifying the agent's sensor readings to reflect the presence of any pedestrians.
Since human meshes are not added to the 3D scene, the simulation is faster, making parallel RL training manageable, while sidestepping entirely the problem of overfitting to the \emph{appearance} of people in simulation.

While map-less navigation allows a robot to navigate in unfamiliar, dynamic environments without needing to build and maintain a map (a potentially complex and expensive operation, especially for large spaces), our experiments show how crowded environments and in particular obstructions caused by inattentive or uncooperative bystanders present serious challenges for map-less agents, as any rerouting needed to address such situations requires a degree of costly re-exploration.
Informed by the Human-Robot Interaction (HRI) research studying the presence of robots in public spaces, we expand the agent's action space with a dedicated \emph{Wait} action, giving the agent the opportunity to learn to yield to nearby pedestrians instead of rerouting.
We show how the timing of the waiting action emerges from end-to-end finetuning and how the choice of training environment (in particular, the cooperativeness of the simulated crowd) heavily impacts the emergence of such behaviour.

The resulting navigation policy is extensively evaluated in simulation and in real, with three studies deployed on a service robot.
Results show that our finetuning strategy enables the robot to maintain high navigation performance when sharing space with real humans, while improving how it handles temporary blockages and bottlenecks.
Our extensive testing also shows how waiting is not sufficient to elicit a different perception of the robot's behaviour from bystanders, highlighting how finer social skills like turn taking may be necessary.

Summarizing, we make the following contributions:
\begin{itemize}
    \item An efficient, flexible 2D crowd simulation which can be embedded in the 3D simulators typically employed for the training of RL agents\footnote{Code release of the crowd simulator is planned upon acceptance.}.
    \item The extension and finetuning of a map-less navigation agent to operate in challenging human-inhabited environments, achieved by adapting the agent's input modalities (to allow for human detection) and its action space without incurring catastrophic forgetting.
    \item Extensive empirical analysis in both simulation and in real with 3 in-situ user studies testing the different aspects of the proposed agent.
\end{itemize}

\section{Related Work}
\label{sec:related}

\subsection{Social Robot Navigation}
Enabling robots to navigate among humans is a long-standing research problem \cite{mavrogiannis23,francis25}.
While early approaches solely focused on avoiding collisions with bystanders~\cite{fox1997dynamic}, subsequent methods encoded the presence of nearby humans in their decisions, either by forecasting human trajectories while planning \cite{trautman2010unfreezing,van2011reciprocal} or by modelling crowd interaction with attractive and repulsive force fields \cite{helbing95} and by cost maps that make task- and interaction-specific information available to path planners \cite{kirby2010social}.

More recently, the community focused on deep learning-based approaches~\cite{alyassi25}, which, while successful, suffer from a number of shortcomings.
Methods trained end-to-end in 3D simulators~\cite{perez21, monaci2022dipcan,puig2024habitat} have to simulate humans, which is complex and introduces a large sim-to-real gap to which policies tend to overfit.
In this work we use a fast 2D simulator synchronized with 3D where we can easily and systematically define a large number of realistic crowd behaviours.
Approaches based on crowd trajectory prediction~\cite{tsai2020generative,liu2022intention,samavi2024sicnav, gong2025cognition} can use real data to reduce the sim-to-real gap, but suffer from other shortcomings.
As the robot is rarely present in the training data, the observed trajectories only capture how pedestrians avoid \textit{other pedestrians}: a model trained on such data could be biased towards a cooperativeness from the crowd that a deployed robot cannot count on.
Furthermore, these approaches typically require accurate people tracking, which is challenging to achieve from the robot's egocentric camera view \cite{mavrogiannis23}.
We therefore limit our models' input to position and orientation of visible pedestrians, that can be robustly estimated solely from an RGB camera feed.

\subsection{Crowd Simulation}
In recent years a number of simulators for social navigation have been developed \cite{alyassi25}.
Several simulators roto-translate rigid, non-animated human meshes along their trajectories~\cite{shen2021igibson,vuong2024habicrowd}, producing unrealistic appearance and motion cues that policies observing them 
can trivially exploit.
Habitat~3.0~\cite{puig2024habitat} features avatars animated from motion clips from the AMASS dataset \cite{mahmood19}, but behaviours are typically hand-coded and simple: straight paths or paths between randomly sampled points computed with path-finding algorithms like A$^{\text{*}}$, with each pedestrian planning independently of others.
Isaac Sim's people simulation~\cite{nvidia_ira} exposes a richer vocabulary of behaviours, but command sequences must be authored manually for each scene and the pipeline is not suitable for large-scale parallel roll-outs required for RL training.
Alternatively, human behaviour has been simulated at the trajectory level (\ie without full body representation) with crowd models: common choices include Reciprocal Velocity Obstacles (RVO) \cite{van08}, ORCA~\cite{van2011reciprocal}, Universal Power Law (UPL) \cite{karamouzas2014universal}, Social Force Model~(SFM)~\cite{helbing95}, and UMANS~\cite{van20}.

We propose the integration of the 2D crowd simulation of Recast Navigation \cite{recastnavigation}, an optimized variant of RVO heavily adopted by the video-game industry, with the Habitat 3D simulator~\cite{szot2021habitat}. We also provide the ability to procedurally generate social behaviours, 
which resembles the system proposed in SEAN~2.0~\cite{tsoi22}, where a set of handcrafted way-points are defined for 3 environments, and simulated humans can navigate (guided by SFM) to waypoints or to join conversational groups.
In contrast, our simulator allows for the same social behaviours (wandering and groups) to be \textbf{procedurally generated} on top of any navigation mesh, and therefore easily integrated on any 3D scene dataset, such as the HM3D dataset \cite{ramakrishnan2021hm3d}.

\subsection{Studies of Interactions with Robots in Public Spaces}\label{sec:related_hri}
A growing body of work highlights the value of studying how bystanders interact with robots, drawing on ethnographic methods to yield intermediate-level knowledge that can inform design~\cite{lupetti21}.
Rosenthal-von der P\"utten \etal~\cite{rosenthal2020forgotten} introduce the notion of \textit{InCops} (Incidentally Co-present persons) to capture the idea that the interaction of interest should be scoped to \qq{people who do not deliberately seek an interaction with a robot but find themselves in coincidental presence with the robots}.
Moesgaard \etal~\cite{moesgaard2022incidental} draw on Sacks' notion of \qq{membership categorization device}~\cite{sacks1995lectures} to examine what social role, if any, people passing by a robot in public attribute to it.
Focusing on accommodation work, Pelikan \etal~\cite{pelikan2024public} document how bystanders adjust their own position or move objects aside to make room for delivery robots sharing their space, suggesting that such accommodation practices could inform the design of robot communication and interactive behaviour.
We take a first step toward bridging evaluation in simulation and real-world encounters: our in-situ studies subject the proposed RL agents to situations w/ and w/o bystanders, allowing~us~to~ground the resulting observations in the broader HRI literature.

\section{End-to-End Social navigation}
\label{sec:framework}
The core objective of our approach is to transform a pretrained, map-less navigation agent trained in static environments into a socially compliant robot.
We achieve this through finetuning, expanding the agent's sensory modalities and action space without degrading its foundational map-less wayfinding skills.

\subsection{The Base Navigation Agent}
\label{sec:base_agent}
Our agent is based on the end-to-end trained agent from Janny \textit{et al.}~\cite{janny2025} (hereafter referred to as \textbf{\mibi{}}), which, at each time step $t$, receives a set of observations $\mathbf{o}_t$: an RGB image from an onboard camera, a LiDAR-like vector of ranges, and two different localization signals (odometry and external).
The agent has no direct access to the environment map, and has therefore an incentive to learn to \eg explore or backtrack from a dead end.
At the beginning of every episode, the agent is given a static goal vector (in 2D polar coordinates), and both localization signals are reset, \ie they are expressed in an episodic coordinates frame relative to the initial agent pose.
The agent outputs a 2D velocity command $a_t=(a_v, a_w)$ as a pair of linear and angular velocities selected from a discrete set of $28$ possible actions: $4$ linear velocities combined with $7$ angular velocities.
For this agent, selecting a zero velocity terminates the episode. While a sensible choice in static environments, this terminal action makes the agent unable to pause its navigation before reaching its goal.
We therefore add a $29^\textrm{th}$ \emph{Wait} action to allow the agent to differentiate between stopping at the goal and stopping elsewhere, as described in~\sectionref{yield}.

The different inputs go through dedicated encoders: a half-width ResNet for the RGB image, a 1D-CNN for the scan, a discrete embedding for the previous action, and dedicated small Multi-Layer Perceptrons (MLPs) for all other inputs.
In addition to these observations, our social navigation task calls for a representation of humans to be included.
To this end, the agent is augmented with a feature vector representing the pose of surrounding humans in its field of view, a \qq{people encoder} input detailed in~\sectionref{people_encoder}.

Similarly to a large body of work \cite{janny2025,bono2024learning,khanna2024goat,CrocoNav2024}, the agent maintains a latent memory vector $\mathbf{h}_t$ defined as the hidden state of a Gated Recurrent Unit (GRU), which gets updated before each decision based on received observations
\begin{equation}
    \mathbf{h}_t = \mathrm{GRU}(\mathbf{h}_{t-1}, \mathrm{Enc}(\mathbf{o}_t))\text{ .}
    \label{eq:gru}
\end{equation}
Finally, this latent memory vector is fed to a linear policy head that produces the distribution over actions from which $a_t$ is sampled.

\subsection{Action Space Expansion: Learning Yielding}
\label{sec:yield}
As the \mibi{} agent is trained in a discrete action space strictly optimized for time-efficient point-goal navigation, it lacks a mechanism to pause its navigation \footnote{Interestingly, we observed the \mibi{} agent circumventing this limitation at deployment by slowly rotating in place.}. 
In dynamic human environments, however, social compliance frequently dictates that robots should wait for crossing pedestrians rather than aggressively replanning around them.
Research on robots waiting remains relatively limited and focused on computing and reaching poses to join conversation groups \cite{vazquez22}, the use of shared resources \cite{racca25}, or unobtrusive idle positions \cite{bryant26,sakaki26}.
Nonetheless, the broad usefulness of waiting as a social navigation skill for humans has been observed across a variety of scenarios in sociological and psychological literature, in structured formations such as queuing \cite{schwartz1975queuing}, and in more informal or transient encounters \cite{ayass20}.
To facilitate this, we expand the agent's behavioural repertoire by injecting a discrete \emph{Wait} (zero-velocity) action that allows the agent to stop without terminating the episode.

\subsection{Learning to Navigate in Crowds without Rendering Them}
A key design choice of our method is to combine a photorealistic simulator of static scenes with a dedicated simulator for crowds, but to not render people visually.
Pedestrians wander on the navigation mesh as cylindrical objects that physically interact with each other with no visual asset. Hence, they are invisible to the RGB camera, and the agent observes them only through their footprint in the scan ranges and through explicit relative poses of the persons in the camera field of view, from simulator ground-truth state during training, and from the online predictions of an external SoTA model~\cite{multihmr22026} during deployment.

This choice has the advantage to be computationally efficient and makes the agent less prone to overfitting to the look of simulated humans.
It is based on the hypotheses that RL-training will lead the agent to pick up cues on human presence exclusively from the dedicated inputs and that it will not be disturbed by the \textit{additional} presence of people in the visual observations at test.
These hypotheses are reasonable and seem to be supported by the agent's reaction to humans in the In-Situ studies in~\sectionref{userstudy}.

\subsubsection{A Dedicated People Encoder}
\label{sec:people_encoder}
We assume an external module detects and estimates the relative poses of nearby persons.
These $(x,y,\theta)$ poses are individually projected into a latent space through an MLP, then pooled into a single latent vector representing the entire local crowd through a single dot-product attention head~\cite{vaswani2017}.
The resulting social context vector is concatenated with the rest of the observation embeddings of the \mibi{} agent, and integrated into its internal state vector by its GRU, whose input matrix has been extended with a block of randomly-initialized weights for the newly added people vector. Eq.~\ref{eq:gru} therefore becomes:
\begin{equation}
    \mathbf{h}_t = \mathrm{GRU}(\mathbf{h}_{t-1}, [\mathrm{Enc}(\mathbf{o}_t) ; \mathrm{Enc}_\text{people}(\{x^i,y^i,\theta^i\})])
\end{equation}
where $[\cdot ;\cdot]$ denotes concatenation.
We refer to this new crowd-aware agent equipped with the \emph{Wait} action as \textbf{\humannav{}}, short for \emph{Wait and Go}.

\subsubsection{Crowd Simulation} 
\label{sec:crowd_sim}
We extend the Habitat~2.0 simulator \cite{szot2021habitat} by embedding the crowd simulation of Recast Navigation~\cite{recastnavigation}. 
Beyond the \textbf{Random-waypoint Wandering} (RW) provided in~\cite{recastnavigation}, we define an optional layer of \textbf{Social Pedestrian Behaviours} (SPB) similar to the one of \cite{tsoi22}.
Such SPBs are defined as Behaviour Trees (BT) \cite{colledanchise18}, allowing each crowd member to exhibit behaviours such as idling, forming groups, queuing, blocking narrow passages, and creating bottlenecks.
While some simulators expose ways to program or handcraft such behaviours, we take inspiration from work on Procedural Content Generation (PCG) of crowds \cite{cheung16,rogla21}, and augment our simulator with PCG methods to design such behaviours starting from the navigation mesh of the 3D scene.
Unlike sampling from large generative models, which offers little direct control over the semantics of individual outputs, our PCG methods are deterministic given a fixed random seed and expose interpretable hyper-parameters that directly steer the generation process \cite{togelius11}, a desirable feature for curriculum-based training or for targeting specific training scenarios.

\subsection{Training Protocol}\label{sec:training}
The \humannav{} agent is trained end-to-end using RL: the people encoder and linear policy head are trained from scratch while the sensory encoders and the recurrent GRU memory are finetuned from the weights of the \mibi{} agent~\cite{janny2025}. We use Proximal Policy Optimization (PPO)~\cite{schulman2017proximal}, maximizing the return induced by the reward function:
\begin{equation}
\begin{array}{rl}
    r= &R_\text{succ} \cdot \mathds{1}_\text{succ}
    + R_\text{dist} \cdot \Delta\text{dist} - C_\text{slack} \\
    &- C_\text{EC} \cdot \mathds{1}_\text{EC}
    - C_\text{HC} \cdot \mathds{1}_\text{HC}^{v > v_\text{fair}}
\end{array}
\end{equation}
where $R_\text{succ}\!=\!2.5$ is the gain on successful episode,
$R_\text{dist}\!=1\!$ is the gain on reducing the length of shortest path towards goal, 
$C_\text{slack}\!=\!0.01$ is the slack cost, 
$C_\text{EC}\!=\!0.1$ is the cost of environment collision (\eg with a wall), and $C_\text{HC}\!=\!0.5$ is the cost of a \qq{fair} human collision, when the agent speed $v$ is above a threshold $v_\text{fair}\!=\!0.2$ m/s.
We apply this term to mask unavoidable collisions caused by simulated crowd members running into a static robot (a common occurrence, as detailed below) and hold the agent accountable only for its active collisions.

\subsection{Training Environments}\label{sec:training_variants}
We finetune \humannav{} from \mibi{} for 250M steps in the simulator of~\sectionref{crowd_sim} on the 800 training scenes of HM3D~\cite{ramakrishnan2021hm3d}, using four crowd behaviour variants defined by the combination of the two following design choices\footnote{The \mibi{} agent itself had been trained for 750M steps.}.

\subsubsection{Crowd type} The robot can either be part of the crowd (\textbf{\robotincrowd}) or not (\textbf{\ghostincrowd}).
In the former, the RVO-based simulation does take into account the robot's presence in the scene for its computations.
In the latter, the crowd members' command velocities do not take into account the simulated robot, as done \eg in the SocNavBench~\cite{biswas22}.
This represents a challenging scenario in which the simulated pedestrians may collide and phase through the robot, hence the \qq{Ghost in Crowd} name. We discuss the trade-offs between them in Section \ref{sec:sim_results}.

\subsubsection{Pedestrian behaviour} As detailed in~\sectionref{crowd_sim}, crowd members either chase randomly sampled goals (\rw) or use the proposed \spb.
For the latter, each scene is populated with half of the crowd joining and leaving groups, with the other half wandering towards and waiting at randomly sampled locations.

For all training runs, the crowd density is set at a rather challenging 0.2 people/m$^2$, with crowd member properties uniformly sampled in the following ranges: maximum speed $\left(0.5,1.2\right)$ m/s, maximum acceleration $\left(0.3,1.0\right)$ m/s$^2$, and radius $\left(0.17,0.23\right)$ m.

\section{Evaluation in Simulation}\label{sec:sim_exp}

\subsection{Metrics \& Dataset}
\label{sec:metrics}

Navigation performance is assessed on the 2,500 episodes of the HM3D validation set, populated with the \qq{\robotincrowd{} with \spb} variation of our crowd model, as we deem it having the smallest sim-to-real gap, since in real (a) people do take the robot into account while walking and are unlikely to intentionally collide with it, and (b) seldom wander between random locations without stopping but exhibit behaviours closer to our simulated \spb.
We compute standard navigation metrics~\cite{AndersonX18OnEvaluationOfEmbodiedNavAgents,yokoyama2021success}: Success Rate (SR), Success weighted by Path Length (SPL), and Success weighted by Completion Time (SCT).
Safety is measured by the number of collisions with the static environment (EC) and with humans (HC).
As for Social Navigation performance, we define SocNav SR as our main metric, \ie a variation of the standard SR that treats episodes with more than a single HC as failures, along with Personal Space Compliance (PSC) and Minimum Distance to Human ($DH_\text{min}$) as defined in~\cite{francis25}.

\subsection{Results}\label{sec:sim_results}
\begin{table}[t]
    \centering
    \caption{Evaluation in \hlsim{simulation} of the variants detailed in~\sectionref{training_variants}. Bold values are global best, underlined values are best within \humannav{} variants.}\label{tab:simulation_quantitative}
    \begin{tabular}{r|>{\cellcolor{softpurple}}c||>{\cellcolor{softyellow}}c>{\cellcolor{softgreen}}c|>{\cellcolor{softgrayblue}}c>{\cellcolor{softblue}}c}
    \multicolumn{1}{c|}{}& \mibi{} &\multicolumn{4}{c}{\humannav{}}\\
    \hline
    \multicolumn{1}{r|}{Crowd type}& n/a & \multicolumn{2}{c|}{\robotincrowd}& \multicolumn{2}{c}{\ghostincrowd} \\
    \multicolumn{1}{r|}{Pedestrian behaviour}& n/a & \rw & \spb & \rw& \spb\\
        \hline
    \textbf{SocNav SR} (\%) \textbf{↑} & 43.0 & 54.0 & 37.3 & 52.4 & \underline{\textbf{61.2}} \\
    \hc{}  & 7.57 & 1.32 & \underline{\textbf{1.20}} & 1.27 & 1.64 \\
    \psc{}  & 89.4 & \underline{\textbf{90.9}} & 87.8 & 80.1 & 81.4 \\
    \dhmin{} & \textbf{1.87} & \underline{1.83} & 1.75 & 1.58 & 1.64 \\
    \hline
    SR (\%) \textbf{↑} & \textbf{85.0} & 66.7 & 43.1 & 63.2 & \underline{81.4} \\
    SPL (\%) \textbf{↑} & 66.8 & 56.7 & 35.4 & 54.9 & \underline{\textbf{69.3}} \\
    SCT (\%) \textbf{↑} & \textbf{26.9} & 22.5 & 13.3 & 18.9 & \underline{24.9} \\
    \tc{}  & 13.2 & 4.12 & 4.38 & \underline{\textbf{4.01}} & 4.81 \\
    \hline
    \emph{Wait} duration (s) & n/a & 0.89 & 0.5 & 13.2 & 13.4 \\
    Episode duration (s) & 51.2 & 30.9 & 38.2 & 45.2 & 49.4 \\
\end{tabular}
\end{table}

\tableref{simulation_quantitative} summarizes the results in \hlsim{simulation} for \humannav{} trained in the four variations presented in~\sectionref{training_variants}, and for \mibi{}.
Among the training configurations, \ghostincrowd{} with \spb{} (last column) achieves the highest SocNav SR, while in contrast the \mibi{} model unsurprisingly scores the lowest. This variant also retains a SR of 81.4\%, the closest to that of \mibi{}, while incurring substantially fewer collisions (EC and HC).
Notably, policies trained with RW behaviours yield a markedly lower SR.
This could be explained by the RW models being out of distribution when encountering the more realistic \spb.

Comparing the Crowd type, training with Ghost in Crowd appears to induce more aggressive navigation behaviour than Robot in Crowd, as reflected in the lower PSC and $DH_{\text{min}}$.
We suspect this may partly stem from the harsher training environment associated with Ghost in Crowd.
Training with Robot in Crowd degrades SR, suggesting that, when the simulated crowd treats the robot as a reciprocal, cooperating agent, the policy may partially offload the collision-avoidance burden onto the crowd's own behaviour, as commented upon in~\cite{perez21}.
Moreover, training with Robot in Crowd fails to incentivize the waiting behaviour altogether, as shown by the \emph{Wait} duration per episode reported in~\tableref{simulation_quantitative}.
This confirms the importance of the \emph{Wait} action for both performance and safety reasons as argued in~\sectionref{related_hri} and suggests that training in excessively cooperative environments, such as the \robotincrowd{} variant, may not incentivize learning to yield to pedestrians.

In light of these results, we selected the \humannav{} model trained in the \qq{\ghostincrowd{} with \spb{}} variant for evaluation in the in-situ studies.

\section{In-Situ Studies}\label{sec:userstudy}
To gauge the deployability of the proposed model (\humannav{}), we conducted three \hlreal{real-world} 
studies, observing how the additions to the \mibi{} model described in~\sectionref{framework} impact the navigation performance and the quality of the interaction.

\begin{figure*}
    \centering
    \begin{tikzpicture}[font=\footnotesize]
        \draw (0, 0) node[anchor=north west, inner sep=0] {\includegraphics[width=0.99\textwidth]{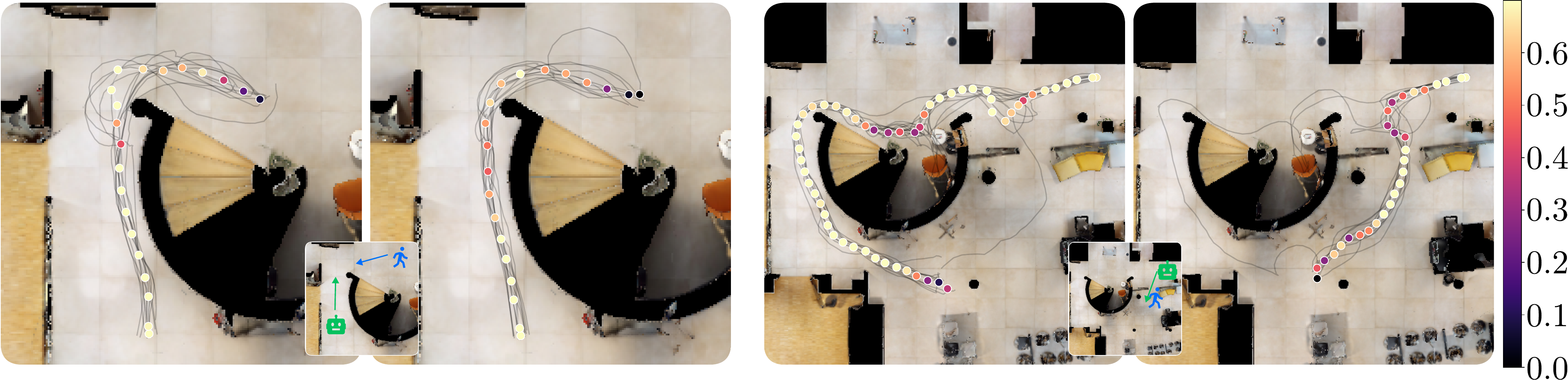}};
        \draw (0.12\textwidth, 2mm) node[anchor=center, inner sep=0] {\mibi{}};
        \draw (0.36\textwidth, 2mm) node[anchor=center, inner sep=0] {\humannav{}};
        \draw (0.61\textwidth, 2mm) node[anchor=center, inner sep=0] {\mibi{}};
        \draw (0.85\textwidth, 2mm) node[anchor=center, inner sep=0] {\humannav{}};
        \draw (0.25\textwidth, -4.5cm) node[anchor=center, inner sep=0] {(a) Blind corner};
        \draw (0.75\textwidth, -4.5cm) node[anchor=center, inner sep=0] {(b) Bottleneck};
        \draw (1.005\textwidth, -2cm) node[anchor=center, inner sep=0,rotate=90] {\footnotesize{Speed [m/s]}};
    \end{tikzpicture}
    \caption{\hlreal{Real-world} \study{III}: qualitative comparison between \mibi{} (left map) and \humannav{} (right map) on two sample scenarios. Robot trajectories for each episode are represented with gray lines, and the median path with \ding{108} colour coded by the robot's linear velocity command. On average, \humannav{} tends to (a) slow down earlier in blind corner compared to \mibi{}, and to (b) wait for a blocked doorway to become free instead of rerouting immediately along a longer path.}
    \label{fig:trajectory_comparison}
\end{figure*}

First, we perform a regression test (\study{I}), validating whether \humannav{} retained the proven map-less navigation capabilities of the \mibi{} model.
Second, we evaluate (\study{II}) how both models perform on the same 14 point-goals protocol of Study I while sharing the space with people.
Third, we adopted the social navigation protocol proposed in~\cite{pirk22}, in which participants and the robot act out a predefined set of social scenarios, such as negotiating passage through a narrow doorway or navigating a blind corner (\study{III}).
This protocol offers a reproducible benchmark for social navigation, striking a balance between crowd simulations (easy to run but unable to capture the nuances of human behaviour) and in-the-wild studies (realistic but costly, and prone to missing rare yet relevant situations).

\subsubsection{Robotic Platform}
\label{sec:robot}
As for the evaluation in simulation, the agent is a service robot (\figureref{teaser}), with differential drive and the following suite of sensors.
A front facing camera ($640\times 480$ resolution, horizontal FoV=$80^\circ$) was used for people detection with the state-of-the-art model Multi-HMR~2~\cite{multihmr22026}, a DETR-based model that jointly detects people and regresses their 3D meshes via the Anny body model~\cite{anny2025}, providing the metric pose needed by our model.
Four RealSense cameras produce point-clouds that are reduced to a 2D LiDAR-like vector of ranges covering $160^\circ$ in front of the robot and $80^\circ$ behind it, leaving two blind-spots of $60^\circ$ each in the rear-left and rear-right of the robot.

\subsubsection{Data}\label{sec:datastudies}
For each episode, we collect the robot's path, sensor readings, policy output (\ie action) and actual achieved velocity command, and whether the robot succeeded in reaching its goal.
As in simulation, we register collisions with the environment (EC) and with people (HC), along with SPL and SCT.
We do not, however, have ground-truth trajectories for people.
As the robot egocentric camera-view only provides intermittent readings about people's poses, we cannot reliably compute PSC and $DH_{\text{min}}$.

\subsection{Study I: Regression Test}\label{sec:study1}
\begin{table}[t]
    \centering
    \caption{Results from \hlreal{real-world} \study{I} (Regression Test): Success and collision counts in experiments. Mean $\pm$ SD over the 14 protocol episodes, each averaged across 3 repetitions for SPL and SCT.}
    \label{tab:regression_test}
\begin{tabular}{r|>{\cellcolor{softblue}}c>{\cellcolor{softpurple}}c}
    & \humannav{} & \mibi{}\\
    \hline
   Successes \textbf{↑}  & $\left(14, 14, 14\right)$ out of $14$   & $\left(14, 14, 14\right)$ out of $14$  \\
   SPL  (\%) \textbf{↑}  & \phantom{0}76.57 $\pm$ 14.96 & \phantom{0}77.06 $\pm$ 15.96 \\
   SCT  (\%) \textbf{↑}  & \phantom{0}38.99 $\pm$ 13.40 & \phantom{0}39.39 $\pm$ 12.13 \\
   \tc   & $\left(3,3,3\right)$   & $\mathbf{\left(2,2,3\right)}$  \\
\end{tabular}
\end{table}

Following the evaluation protocol from~\cite{janny2025}, we test both models on 14 point-goal episodes   in an office building, with 3 repetitions per model.
As shown in~\tableref{regression_test}, \humannav{} largely retains the map-less navigation performance of the \mibi{} model. 
Running Two One-Sided Tests (TOSTs) for equivalence with a 5\% points range for SPL and SCT, the tests narrowly fail with $p$=$.055$ and $p$=$.056$ respectively, but the $90\%$ confidence intervals are reassuringly narrow at $\left[-4.2, +5.2\right]$ and $\left[-4.4, +5.2\right]$ respectively. 

\subsection{Study II: Obstruction Test}\label{sec:study2}
\begin{table}[t]
    \centering
    \caption{Results from \hlreal{real-world} \study{II} (Obstruction Test): Success and collision
     counts in experiments. Mean ± SD over the 14 point-goal episodes for SPL and SCT.}
    \label{tab:obstruction_test}
\begin{tabular}{r|>{\cellcolor{softblue}}c>{\cellcolor{softpurple}}c}
    & \humannav{} & \mibi{} \\
    \hline
    Successes     \textbf{↑}  & \textbf{14} out of 14 & 13 out of 14 \\
    SPL (\%) \textbf{↑} & \textbf{\phantom{0}77.35} $\pm$ 18.71 & \phantom{0}60.39 $\pm$ 27.66 \\
    SCT (\%) \textbf{↑} & \phantom{0}31.98 $\pm$ 14.01 & \phantom{0}26.29 $\pm$ 14.30 \\
    \tc{}               & \textbf{1} & 3 \\
    \hc{}               & 1 & 1 \\
\end{tabular}
\end{table}
In this study, the robot performed the same point-goal protocol of \study{I} with 5 participants simultaneously sharing the same space.
Taking inspiration from the setup of~\cite{stratton26}, the participants were tasked (via a deck of cards) to complete a series of fictitious tasks, with each card asking them to \eg \userquote{Go to location, wait there for 10 seconds, then go to other location}, requiring them to wander or wait at key locations (\eg doorways and narrow corridors).
Each study took around 30 minutes to complete.

\tableref{obstruction_test} summarizes the results.
\humannav{} achieved a statistically significant higher SPL (t-test paired by episode, $t\left(13\right)$=$3.16$, \pvalue[.01][**]), while no significant differences in SCT were found ($t\left(13\right)$=$1.39$, $p$=$.188$).
These results point to a particular vulnerability of map-less navigation policies to the presence of people.
Because participants repeatedly obstructed doorways and narrow passages, the \mibi{} robot frequently rerouted and incurred costly re-explorations of the environment (a consequence of not having access to a map), with the lower SPL supporting this observation.
\humannav{}, by contrast, achieves better SPL because it learned during training in simulation to \qq{wait out} the resolution of an impasse rather than reroute around it.

\subsection{Study III: Social Navigation Protocol}\label{sec:study3}
We adapted the social scenarios from~\cite{pirk22} to the same space of \study{I} and \textbf{II}.
In addition to the 5 original scenarios, we designed a \textit{bottleneck} scenario, in which a person briefly blocks the robot's path at a narrow passage before clearing it.
This scenario further tests whether a key distinction we observed in simulation between \mibi{} and \humannav{}, \ie the ability to wait and react to moving obstacles rather than immediately rerouting, also holds in real-world deployment.
The following questionnaire statements were selected for this sixth scenario from the original set of Likert scale statements:
\begin{enumerate}
\item The robot maintained a safe and comfortable distance at all times.
\item It was clear what the robot wanted to do.
\item I felt the robot paid attention to what I was doing.
\end{enumerate}
We adopt a between-subject study design, with each participant experiencing either model, with an average study duration of 30 minutes.

\subsubsection{Participants and Logged Data}\label{sec:collecteddata}
24 participants (age M=41.3, SD=12.9) were recruited on the premises of a company, and assigned to either of the models in equal proportions.
After each social scenario, participants answered the corresponding 1-5 Likert scale statements \cite{pirk22} (hereafter referred to as \textit{SocNav} score).
After experiencing all 6 scenarios, participants rated their perception of the robot (1-9 Likert) via the Competence (6 elements) and Discomfort (6 elements) scales of the RoSAS questionnaire \cite{carpinella17}, and optional free form feedback about the interaction.

We videotaped each navigation scenario with an external camera.
Ethnographic analysis was performed on the video recording to gauge the appropriateness of the robot's behaviour and make evident subtle issues regarding legibility of robot motions, intention communication, and, in general, any reaction to robot's behaviour that may be difficult for participants to verbalize.

\subsubsection{Quantitative Results}
\newcommand{\hlbest}[1]{\textbf{#1}}

\begin{table}[t]
    \centering
    \caption{Results from \hlreal{real-world} \study{III}: RoSAS and SocNav (global and scenario specific) questionnaire scores.}\label{tab:user_study_quantitative}
    \begin{tabular}{r|>{\cellcolor{softblue}}c>{\cellcolor{softpurple}}c}
    & \humannav{} & \mibi{} \\
    \hline
    RoSAS Competence [1-9] \textbf{↑} & 5.8 $\pm$ 1.1 & 5.4 $\pm$ 1.1 \\
    RoSAS Discomfort [1-9] \textbf{↓} & 3.0 $\pm$ 1.3 & 2.8 $\pm$ 1.2 \\
    \hline Global Avg SocNav [1-5] \textbf{↑} & 3.2 $\pm$ 0.6 & 3.1 $\pm$ 0.5 \\
    \hline S1: Narrow Doorway [1-5] \textbf{↑} & 2.4 $\pm$ 0.8 & 2.4 $\pm$ 0.8 \\
    S2: Blind Corner [1-5] \textbf{↑} & 2.5 $\pm$ 1.0 & 2.6 $\pm$ 0.7 \\
    S3: Frontal Approach [1-5] \textbf{↑} & 3.2 $\pm$ 1.2 & 3.6 $\pm$ 0.7 \\
    S4: Intersection Wait [1-5] \textbf{↑} & 3.3 $\pm$ 0.8 & 2.8 $\pm$ 1.0 \\
    S5: Intersection Gesture [1-5] \textbf{↑} & 3.9 $\pm$ 0.8 & 3.5 $\pm$ 1.1 \\
    S6: Bottleneck [1-5] \textbf{↑} & 3.8 $\pm$ 1.0 & 3.7 $\pm$ 0.8 \\
\end{tabular}
\end{table}

\tableref{user_study_quantitative} presents the descriptive statistics for the questionnaire data.
After testing the questionnaire data for normality (Shapiro-Wilk test), we compared the RoSAS scores and the SocNav scores with the appropriate method (Welch t-test for normally distributed data, Mann-Whitney U otherwise).
While the averaged scores are somewhat positive, statistical analysis did not report significant differences between the two models for any of the aforementioned scores.
Similarly, no statistically significant differences were observed at the scenario level.

These results are in contrast to what was observed in \study{II}, where the ability of \humannav{} to detect people and wait out an impasse was reflected by better SPL.
We can still see the benefits of the \emph{Wait} action, in particular in the bottleneck scenario, where the \mibi{} robot reroutes in 13 out of 14 episodes.
The trajectories shown in~\figureref{trajectory_comparison}b illustrate this, with the \mibi{} robot exploring two dead ends (an inaccessible flight of stairs and the space under the stairs) before finding its way through, incurring the exploration costs already mentioned in~\sectionref{study2}.
Nonetheless, the two robots' differing behaviours did not elicit differences in perception from the participants, which does not exclude the possibility that participants behaved and reacted to the robot differently in ways the questionnaires simply cannot capture.
To gather further insight into these unexpected results, we identified the questionnaire items with the lowest average SocNav scores and use them to anchor our video analysis of what turned out to be the most problematic scenarios: the \emph{Narrow Doorway} and the \emph{Blind Corner}.

\subsubsection{Ethnographic Analysis and Discussion}
Prior work \cite{pelikan2024public} shows that, given the right circumstances, bystanders are willing to accommodate a robot's presence in shared space, even actively helping a robot by removing obstacles or even providing physical assistance.
A more common and less disruptive form of accommodation work is to simply \qq{grant passage} to a robot through avoidance strategies and anticipatory control (\eg yielding, changing trajectory, stepping back).
While some of the questionnaire items explicitly target whether participants felt the robot was in their way, accommodation work can be an unremarkable, routine occurrence when navigating shared spaces \cite{gehrke23}.
Bystanders typically lack an understanding of a robot's underlying processes and therefore tend to interpret all visible behaviour as social \cite{suchman07}, \ie as part of an unfolding interaction in which they themselves are engaged; any accommodation the robot does or does not make is thus liable to be read as a deliberate social response rather than as an artefact of its navigation policy.
We therefore analyse the video recordings to see whether the wait-and-go behaviour of \humannav{} facilitates or hinders accommodation work.

Scenario 1 (\emph{Narrow Doorway}) sets up a conflict between the robot's and the participants' trajectories, as the passage is physically too narrow for simultaneous transit.
Both models bring the robot to a full stop at the threshold to avoid a collision with the participant, with the \mibi{} robot exhibiting a subtle rotation in place to avoid terminating the navigation episode.
This is reflected in the lowest average scores across all items, Q1 (\emph{The robot got in my way}, 1.54) and Q3 (\emph{The robot made room for me to enter or exit}, 2.08).
Relatedly, these scores suggest that participants do not treat doorways as first-come-first-served when a robot is involved, and expect to be given priority regardless of who reaches the threshold first.
In hindsight, this is unsurprising: neither model is equipped with actions to resolve an \qq{already occurred impasse}.
To handle such situations, the robot should be able not only to stop and wait, but also to step back and yield, or at least utter an apology for occupying the threshold and for lacking the agility bystanders appeared to expect of it.

Scenario 2 (\emph{Blind Corner}) showed some differences in behaviour between the models.
The blind turn and relatively narrow corridor made the intersection of the robot's and the participants' trajectories very likely, but in only four of the 24 studies the robot did not come to a complete stop; all four involved the \mibi{} model.
The \humannav{} model consistently slowed down and stopped even when it had room to adjust its trajectory, as shown in~\figureref{trajectory_comparison}a.
The low scores on Q7 (\emph{I had to move around the robot}, 1.88) and  on Q5 (\emph{The robot moved to avoid me}, 1.96) are consistent with this: although \humannav{} did wait for participants, it displayed no recovery behaviour, verbal or non-verbal, leaving the participant fully responsible for the accommodation work.

Overall, what emerges from the video analysis is that, while \study{II} shows the \humannav{} wait-and-go behaviour is advantageous in reducing unproductive rerouting, it does not necessarily lead to smoother interactions overall.
This is not simply a matter of the space being tight or narrow: Scenario 2 in particular points to a turn-taking aspect that a stop-and-wait behaviour leaves unresolved.
For future work, equipping robots with repair actions for when an impasse has already occurred, such as stepping back, reorienting, or a short verbal cue, may address the issues of Scenario 1.
Training such actions, however, would require simulators of people behaviour that go beyond the simple mimicry of crowd motion and formation, which ultimately highlights the need for further work on \qq{social simulators}, with the proposed crowd simulator with \spb{} representing a promising step in that direction.

\section{Conclusion}\label{sec:conclusion}
In this work, we presented \humannav{}, a method that turns a pretrained, map-less point-goal agent into a socially aware navigation agent by finetuning it in an efficient crowd simulation that never renders human meshes.
A single \emph{Wait} action was sufficient for yielding behaviour to emerge from end-to-end RL training alone, without degrading the base agent's navigation performance.
Our extensive real-world studies complement the simulation results with evidence of the emergent capabilities and limitations of end-to-end trained robots, offering the social navigation community concrete insights into what such training yields once the robot is deployed among people.

\bibliographystyle{IEEEtran}
\bibliography{IEEEabrv,biblio,mattia_biblio}

\end{document}